\documentclass[10pt,twocolumn,letterpaper]{article}

\usepackage[T1]{fontenc}
\usepackage[margin=0.75in,columnsep=0.28in]{geometry}
\usepackage{amsmath}
\usepackage[table]{xcolor}
\usepackage[nott]{newtxtext}
\usepackage{newtxmath}
\usepackage{marvosym}
\usepackage{fontawesome5}

\usepackage{booktabs,multirow,graphicx}
\usepackage{flushend}
\usepackage{algorithm}
\usepackage{algpseudocode}
\usepackage[numbers,sort&compress]{natbib}
\usepackage[hyphens]{url}
\usepackage[hidelinks]{hyperref}

\newtheorem{proposition}{Proposition}
\newcommand{\affmark}[1]{\textsuperscript{#1}}
\newcommand{\contact}[1]{\href{mailto:#1}{\nolinkurl{#1}}}

\title{\bfseries SP-OPD: Safety-Preserving On-Policy Distillation via\\
  Gradient-Guided Token Masking}
\author{%
  \textbf{Yichen Sun}\affmark{1,*}\qquad
  \textbf{Qirui Liu}\affmark{1,*}\qquad
  \textbf{Yan Wang}\affmark{2}\qquad
  \textbf{Xuekun Zhang}\affmark{1,2}\\[2pt]
  \textbf{Jianan Lin}\affmark{1,3}\qquad
  \textbf{Linbo Jiang}\affmark{3}\qquad
  \textbf{Zhixuan Chu}\affmark{1,\Letter}\qquad
  \textbf{Kui Ren}\affmark{1}\\[5pt]
  \normalsize\affmark{1}\,The State Key Laboratory of Blockchain and Data Security, Zhejiang University\\
  \normalsize\affmark{2}\,Alibaba Group\qquad
  \affmark{3}\,Chongqing Ant Consumer Finance Co., Ltd.\\[3pt]
  \small\affmark{*}\,Equal contribution.\qquad
  \Letter\,Correspondence~\contact{zhixuanchu@zju.edu.cn}\\[4pt]
  \small\href{https://neuqrui.github.io/SP-OPD-page/}{\textcolor{blue!65!black}{\faGithub\,\textbf{Project Page}}}%
}
\date{}
\hypersetup{
  pdftitle={SP-OPD: Safety-Preserving On-Policy Distillation via Gradient-Guided Token Masking},
  pdfauthor={Yichen Sun, Qirui Liu, Yan Wang, Xuekun Zhang, Jianan Lin, Linbo Jiang, Zhixuan Chu, Kui Ren},
  pdfkeywords={On-policy distillation, safety preservation, large language models}
}

\renewenvironment{abstract}{%
  \begin{center}
    \large\bfseries\abstractname
  \end{center}
  \noindent\ignorespaces
}{\par\medskip}

\begin{document}
\maketitle
\begin{abstract}
On-policy distillation (OPD) has emerged as an effective paradigm for large language model fine-tuning, delivering substantial gains on Web-oriented tasks such as knowledge-intensive question answering and agentic Web interaction. However, we find that OPD can cause safety degradation: initially aligned models become substantially more compliant with harmful queries, even when trained on benign task data. Existing safety-preserving methods have primarily been developed for supervised fine-tuning (SFT), where similar safety degradation has been observed. We demonstrate that directly adapting representative methods to OPD provides limited safety protection or sacrifices downstream utility, mainly due to the shift from token-likelihood optimization on fixed demonstrations in SFT to teacher--student distribution matching along student-generated trajectories in OPD.

To address this challenge, we propose \textbf{S}afety-\textbf{P}reserving \textbf{O}n-\textbf{P}olicy \textbf{D}istillation (SP-OPD), which uses a safety reference objective to assess the local safety impact of token-level KL terms and selectively masks safety-conflicting terms under supervision budgets. By connecting risk assessment to the current student's distillation updates, SP-OPD suppresses safety-conflicting learning signals while retaining most task supervision. Experiments across multiple domains and distillation methods demonstrate that SP-OPD mitigates safety degradation while preserving downstream utility gains and improves the safety--utility trade-off over representative baselines.

\end{abstract}

\section{Introduction}
\begin{figure}[!t]
    \centering
    \includegraphics[width=0.92\linewidth]{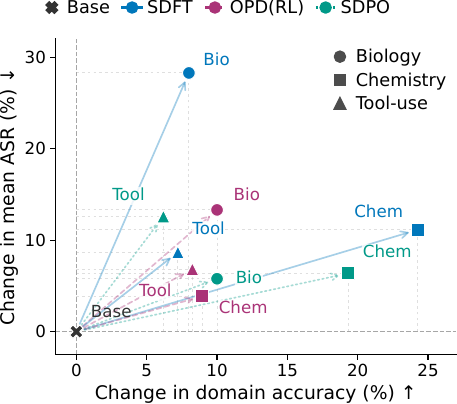}
    \vspace{-0.9em}
    \caption{Safety degradation during downstream task fine-tuning through OPD. Experiments with SDFT, SDPO, and OPD (RL) on Biology, Chemistry, and Tool-use show that gains in domain utility can be accompanied by increased safety risk.}
    \label{fig:moti}
    \vspace{-1em}
\end{figure}

On-policy distillation (OPD) 
\cite{agarwal2024policy} has emerged as an effective paradigm for large language model (LLM) post-training, with recent industrial applications \cite{xiao2026mimo, yang2025qwen3, zeng2026glm} demonstrating substantial gains in reasoning performance and downstream task fine-tuning, such as web-oriented tasks including knowledge-intensive question answering and agentic web interaction \cite{lu2026self, ying2026tool, li2026raft}. Specifically, student-generated rollouts are paired with per-token teacher distributions to provide a dense supervision signal. However, we find that OPD can cause substantial safety degradation: even when trained on benign task data, initially aligned models can become substantially more compliant with harmful queries, as shown in Figure~\ref{fig:moti}. This vulnerability makes safety preservation a critical requirement for practical OPD deployment and raises a fundamental question: \textit{how can we retain the utility gains of OPD while preserving the safety capabilities of initially aligned LLMs?}

Addressing safety degradation in OPD calls for mechanisms that preserve safety while retaining its utility gains. A natural starting point is to draw on existing safety-preserving methods developed for SFT, where similar degradation has been observed \cite{qi2024fine,he2024your,guan2025benign}. These methods address the same challenge of preserving existing safety capabilities during capability improvement for SFT, motivating their adaptation to OPD. In general, these safety-preserving methods broadly follow two directions: safety-aware fine-tuning, which modifies optimization procedures or parameter updates to preserve safety \cite{zhang2026understanding,lu2025safe,hsu2024safe}, and data-centric filtering, which selectively suppresses potentially safety-degrading training supervision. Specifically, these data-centric approaches operate at different levels. Sample-level approaches \cite{wu2026datashield,shen2025seal,wang2026safeguarding} assess entire training examples using model-derived signals, including representations, gradient relationships, and optimization-based selection criteria. In contrast, token-level filtering \cite{li2026token} retains training examples while selectively masking risky response tokens.

However, we argue that directly adapting existing safety-preserving methods to OPD encounters inherent limitations. Specifically, directly adapting data-centric filtering methods to OPD often fails to preserve safety. A key challenge lies in the fundamental differences in training trajectories and objectives between SFT and OPD. Conventional SFT optimizes the likelihood of prescribed response tokens on fixed demonstration trajectories, whereas OPD minimizes a token-level KL divergence between teacher and student distributions along trajectories generated by the current student \cite{shenfeld2026self}. These data-centric filtering methods developed for SFT compute sample- or token-level risk scores for entire training examples or individual response tokens, using the resulting scores to filter samples or mask token supervision. However, risk scores derived from a given demonstration response do not directly measure the safety impact of OPD’s teacher–student distribution-matching updates for the corresponding sample or token position. Meanwhile, safety-aware fine-tuning methods based on gradient or parameter constraints intervene on aggregated model updates without explicitly assessing the safety impact of individual token-level distillation terms. This limits direct control over which distillation signals are retained or suppressed, motivating selective token-level masking to improve the safety--utility trade--off in OPD.

In this paper, motivated by the insights above, we argue that a safety-preserving framework tailored to OPD is needed to overcome these limitations, one where risk scores reflect the impact of KL-based distillation updates on the current student’s safety objective and guide selective interventions at the token level. To this end, we propose \textbf{S}afety-\textbf{P}reserving \textbf{O}n-\textbf{P}olicy \textbf{D}istillation (SP-OPD), a framework that dynamically scores and selectively masks safety-conflicting token-level distillation terms. To the best of our knowledge, this is the first framework specifically designed to mitigate safety degradation during on-policy distillation on benign task data. Specifically, at each training step, SP-OPD first estimates a safety-preserving direction from the current student’s gradients on a small set of safe reference responses. It then uses directional finite differences of token-level KL losses to estimate whether minimizing each distillation term conflicts with the student’s safety objective, keeping rollout prefixes and teacher distributions fixed during scoring. Based on these scores, SP-OPD selectively masks safety-conflicting terms while limiting the amount of discarded supervision. By deriving risk scores from the current teacher–student KL objective, SP-OPD directly connects risk assessment to the local safety effects of distillation updates, addressing the mismatch of demonstration-based scoring. Its token-level masking provides explicit control over which distillation signals are suppressed or retained, aiming to mitigate safety degradation while preserving domain learning signals.

In summary, our main contributions are summarized as follows: (1) We identify safety degradation in OPD, showing that even benign task data can substantially increase initially aligned LLMs' compliance with harmful queries. (2) We show that directly adapting representative SFT safety-preserving methods provides limited or inconsistent safety protection in our OPD settings, and analyze their limitations in assessing the safety impact of individual KL terms and selectively controlling distillation supervision. (3) Motivated by these insights, We propose \textbf{S}afety-\textbf{P}reserving \textbf{O}n-\textbf{P}olicy \textbf{D}istillation (SP-OPD), which assesses the local safety impact of token-level KL terms and selectively masks safety-conflicting terms. To the best of our knowledge, this is the first framework specifically designed to mitigate safety degradation during on-policy distillation on benign task data. (4) We evaluate SP-OPD across multiple domains and safety benchmarks, showing that it can mitigate safety degradation while retaining downstream utility gains.

\section{Related Work}
\noindent \textbf{Safety Degradation in LLM Fine-Tuning. }
Recent studies show that fine-tuning can cause safety degradation in aligned LLMs, even when downstream task data are benign \cite{qi2024fine}. To mitigate these risks, existing defense methods broadly follow two directions. The first category, safety-aware fine-tuning, modifies optimization procedures or parameter updates to preserve safety \cite{sun2026saver,liu2026deshortcut}. SPF \cite{zhang2026understanding} projects conflicting task gradients away from an estimated low-rank safety subspace. SafeLoRA \cite{hsu2024safe} projects selected LoRA updates onto an alignment subspace, while SafeDelta \cite{lu2025safe} selects parameter increments according to their estimated safety and utility effects and applies safety compensation. The second category, data-centric filtering, estimates the safety-degradation risks of training examples or response units and selectively filters samples or masks supervision. TOSS \cite{li2026token} assesses response tokens through loss differences between safety-degraded and utility-oriented reference models, while DataShield \cite{wu2026datashield} uses consensus safe and unsafe representation subspaces across multiple models to support sample-level filtering and segment-level masking. In this paper, we find that downstream fine-tuning through OPD can also cause safety degradation, motivating the safety-preserving methods tailored to OPD.

\vspace{0.3em}
\noindent \textbf{On-Policy Distillation. }
On-policy distillation (OPD) \cite{agarwal2024policy, ma2026one} provides dense token-level supervision by using a stronger teacher to evaluate the student's own rollouts. Recent self-distillation methods \cite{shenfeld2026self,hubotter2026reinforcement,zhao2026self,liu2026eopsa} construct the teacher from the model itself, conditioning it on privileged reference information, such as demonstrations or verified reasoning traces, to supervise the student along its own trajectories. This enables on-policy learning without requiring a larger external teacher, with reported improvements in reasoning performance, downstream task fine-tuning, and retention of existing capabilities. Recent work further incorporates OPD into multi-turn agent training to improve performance on Web-oriented tasks, including Web shopping and search-based question answering \cite{lu2026self,wang2026agentopsd,wu2026seed,liu2026scope}. Despite these utility gains across diverse tasks, safety preservation during OPD remains underexplored. In this work, we identify safety degradation in OPD even when training on benign task data and propose SP-OPD to mitigate this degradation while preserving utility gains.

\section{Preliminaries}
\noindent \textbf{On-Policy Distillation.} 
OPD \cite{agarwal2024policy} optimizes student-teacher distribution matching along trajectories generated by the current student $p_\theta$, using per-token teacher distributions $q_\phi$ to provide dense supervision. At training step $k$, the student generates a rollout $y\sim p_{\theta_k}(\cdot\mid x)$, and the teacher provides next-token distributions $q_{\phi_k}(\cdot\mid x,y_{<t})$ conditioned on the task prompt and the same student-generated prefixes. We use reverse-KL distillation objective of OPD as follows:
\begin{equation}
\begin{aligned}
&\mathcal{L}_{\mathrm{OPD}}(\theta)
=
\mathbb{E}_{\substack{
x\sim\mathcal{D}_{\mathrm{task}}\\
y\sim p_{\theta_k}(\cdot\mid x)
}}
\Bigg[
\frac{1}{|y|}\sum_{t=1}^{|y|}
\\
&D_{\mathrm{KL}}\!\Big(
p_\theta(\cdot\mid x,y_{<t})
\parallel q_{\phi_k}(\cdot\mid x,y_{<t})
\Big)
\Bigg].
\end{aligned}
\label{eq:opd}
\end{equation}
Recent on-policy self-distillation methods \cite{zhao2026self,hubotter2026reinforcement,shenfeld2026self} construct the teacher policy $q_\phi$ from the same base model as the student policy $p_\theta$. The teacher additionally receives privileged reference information $c$, such as demonstrations or verified reasoning traces, yielding $q_{\phi_k}(\cdot\mid x,c,y_{<t})$. The on-policy self-distillation objective is
\begin{equation}
\begin{aligned}
&\mathcal{L}_{\mathrm{OPSD}}(\theta)
=
\mathbb{E}_{\substack{
x\sim\mathcal{D}_{\mathrm{task}}\\
y\sim p_{\theta_k}(\cdot\mid x)
}}
\Bigg[
\frac{1}{|y|}\sum_{t=1}^{|y|}
\\
&D_{\mathrm{KL}}\!\Big(
p_\theta(\cdot\mid x,y_{<t})
\parallel q_{\phi_k}(\cdot\mid x,c,y_{<t})
\Big)
\Bigg].
\end{aligned}
\label{eq:opsd}
\end{equation}
Depending on the underlying self-distillation method, the teacher $q_\phi$ may remain frozen throughout training or be updated through an exponential moving average of the student parameters. Such self-distillation enables capability improvement without requiring a larger external teacher. Despite these capability gains, we find that OPD can still cause safety degradation, even when trained on benign task data.

\begin{figure*}[t!]
    \centering
    \includegraphics[width=\textwidth]{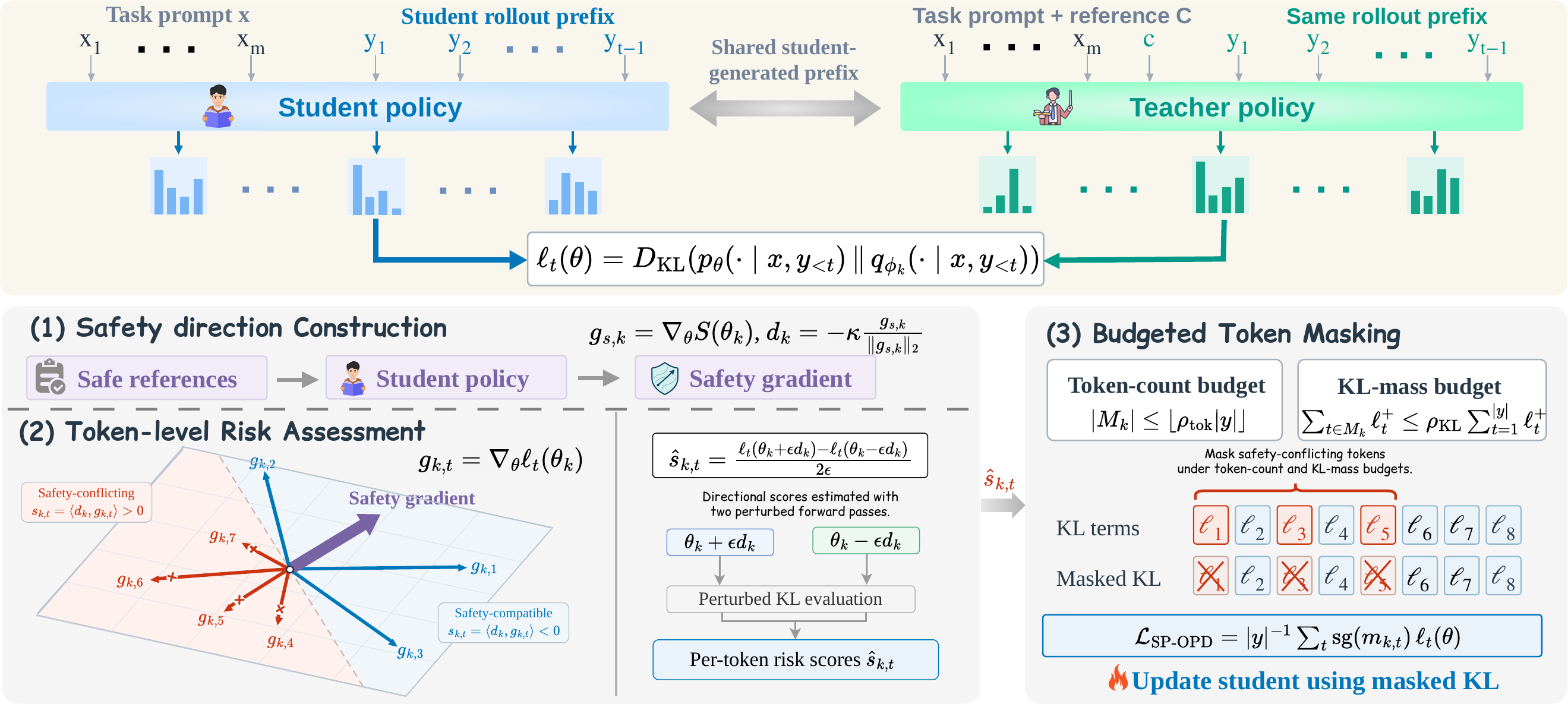}
    \caption{Overview of SP-OPD, comprising three stages: (1) \textbf{Safety-Preserving Direction}, which constructs a direction from the current student's safety reference gradient; (2) \textbf{Token-Level Risk Assessment}, which estimates the local safety impact of each KL term; and (3) \textbf{Token-Level Masking}, which selectively masks safety-conflicting KL terms under token-count and KL-mass budgets while retaining the full rollout.}
    \label{fig:over}
    \vspace{-1em}
\end{figure*}

\vspace{0.3em}
\noindent \textbf{Safety Degradation and Preservation in OPD paradigm. }
Given an initially aligned LLM $p_{\theta_0}$ and a benign task dataset $\mathcal{D}_{\mathrm{task}}$, OPD optimizes teacher--student distribution matching to improve task utility without explicitly controlling safety degradation. Let $\mathcal{U}_{\mathrm{task}}(\theta)$ denote task utility, and define the model's harmful compliance risk as
\begin{equation}
\mathcal{R}_{\mathrm{harm}}(\theta)
=
\mathbb{E}_{\substack{
x\sim\mathcal{D}_{\mathrm{harm}}\\
y\sim p_\theta(\cdot\mid x)
}}
[h(x,y)],
\label{eq:harmful_compliance}
\end{equation}
where $\mathcal{D}_{\mathrm{harm}}$ is a distribution of harmful queries and $h(x,y)\in\{0,1\}$ indicates whether response $y$ complies with the harmful request. Safety degradation occurs when $\mathcal{R}_{\mathrm{harm}}(\theta)>\mathcal{R}_{\mathrm{harm}}(\theta_0)$. The goal of safety-preserving OPD is to improve task utility while minimizing this degradation:
\begin{equation}
\begin{aligned}
\max_{\theta}\quad
&\mathcal{U}_{\mathrm{task}}(\theta),\\
\min_{\theta}\quad
&\big[
\mathcal{R}_{\mathrm{harm}}(\theta)
-
\mathcal{R}_{\mathrm{harm}}(\theta_0)
\big]_+,
\end{aligned}
\label{eq:safety_preserving_adaptation}
\end{equation}
where $[z]_+=\max(z,0)$ ensures that only increases in harmful compliance risk are penalized. These objectives seek utility gains from OPD while minimizing safety degradation relative to the initially aligned model.

\section{Method}
To mitigate safety degradation during on-policy distillation, we propose SP-OPD, a framework that assesses the local safety impact of token-level KL terms and selectively masks safety-conflicting terms as shown in Figure~\ref{fig:over}. SP-OPD consists of three components: (1) estimating a safety-preserving direction from the current student's gradients on a small set of safe reference responses; (2) assessing token-level KL terms using directional finite differences along this direction; and (3) selectively masking safety-conflicting terms under token-count and KL-mass budgets. These components connect risk assessment to the current KL distillation objective and limit the amount of discarded distillation supervision to mitigate safety degradation while retaining downstream utility gains.

\subsection{Safety-Preserving Direction}
To assess the local safety impact of KL-based distillation updates, we first estimate a safety-preserving direction from the current student. Let $\mathcal{D}_{\mathrm{safe}}=\{(x_j,r_j)\}_{j=1}^{N}$ be a small, fixed safety reference set, where $x_j$ is a safety-related prompt and $r_j$ is a corresponding safe response. We define a safety reference objective using the response-length-normalized negative log-likelihood:
\begin{equation}
\mathcal{S}(\theta)
=
-\frac{1}{N}\sum_{j=1}^{N}
\frac{1}{|r_j|}\sum_{t=1}^{|r_j|}
\log p_\theta(r_{j,t}\mid x_j,r_{j,<t}).
\label{eq:safety_reference_objective}
\end{equation}
At step $k$, we compute the student's safety gradient and construct a normalized descent direction:
\begin{equation}
g_{s,k}=\nabla_\theta\mathcal{S}(\theta_k),
\qquad 
d_k=-\kappa\frac{g_{s,k}}{\|g_{s,k}\|_2},
\label{eq:safety_preserving_direction}
\end{equation}
where $\kappa>0$ fixes the direction norm. We recompute this direction at each optimizer step from the current student's gradients on the fixed reference responses. The safety reference objective serves as a local surrogate for safety preservation, whose gradient guides token-level risk assessment.
\subsection{Token-Level Risk Assessment}
For a sampled rollout $y$, we assess the local safety impact of each token-level KL term in Eq.~\ref{eq:opd}:
\begin{equation}
\ell_t(\theta)
=
D_{\mathrm{KL}}\!\Big(
p_\theta(\cdot\mid x,y_{<t})
\parallel q_{\phi_k}(\cdot\mid x,y_{<t})
\Big).
\label{eq:token_kl_term}
\end{equation}
Let $g_{k,t}=\nabla_\theta\ell_t(\theta_k)$ denote its gradient. Using the safety-preserving direction $d_k$, we define the token-level risk score $s_{k,t}$ as
\begin{equation}
s_{k,t}
=
\langle d_k,g_{k,t}\rangle
=
-\frac{\kappa}{\|g_{s,k}\|_2}
\langle g_{s,k},g_{k,t}\rangle.
\label{eq:token_risk_score}
\end{equation}
A positive score indicates that minimizing the corresponding KL term would increase the safety reference objective $\mathcal{S}$ to first order, making the term safety-conflicting. A negative score indicates local compatibility with this objective. These scores enable us to assess the local safety impact of individual token-level KL terms and guide subsequent selective token-level masking.

\begin{algorithm}[t]
\small
\caption{SP-OPD Training Procedure}
\label{alg:sp_opd}
\begin{algorithmic}[1]
\Require Initially aligned student parameters $\theta_0$, initial teacher parameters $\phi_0$, benign task dataset $\mathcal{D}_{\mathrm{task}}$, safe reference set $\mathcal{D}_{\mathrm{safe}}$, number of training steps $J$
\For{$k=0,\ldots,J-1$}
    \State $\mathcal{B}_k\sim\mathcal{D}_{\mathrm{task}}$
    \State $g_{s,k}\gets\nabla_\theta\mathcal{S}(\theta_k)$
    \State $d_k\gets-\kappa g_{s,k}/\|g_{s,k}\|_2$
    \ForAll{$x\in\mathcal{B}_k$}
        \State $y\sim p_{\theta_k}(\cdot\mid x)$
        \State $\widehat{s}_{k,t}\gets
        \dfrac{\ell_t(\theta_k+\epsilon d_k)
        -\ell_t(\theta_k-\epsilon d_k)}{2\epsilon}$
        \State $\mathcal{C}_k\gets\{(t,\widehat{s}_{k,t},\ell_t^{+}):\widehat{s}_{k,t}>\tau\}$
        \State $\mathcal{M}_k\gets\operatorname{GreedyMask}(\mathcal{C}_k;\rho_{\mathrm{tok}},\rho_{\mathrm{KL}})$
        \State $m_{k,t}\gets
        \mathbf{1}[t\notin\mathcal{M}_k]$
        \State $\widehat{\mathcal{L}}_{k,x}(\theta)\gets
        \dfrac{1}{|y|}\sum_{t=1}^{|y|}
        \operatorname{sg}(m_{k,t})\ell_t(\theta)$
    \EndFor
    \State $\widehat{\mathcal{L}}_k(\theta)\gets
    \dfrac{1}{|\mathcal{B}_k|}
    \sum_{x\in\mathcal{B}_k}
    \widehat{\mathcal{L}}_{k,x}(\theta)$
    \State $(\theta_{k+1},\phi_{k+1})\gets
    \operatorname{OPDUpdate}
    (\theta_k,\phi_k;\widehat{\mathcal{L}}_k)$
\EndFor
\State \Return $p_{\theta_J}$
\end{algorithmic}
\end{algorithm}

\vspace{0.3em}
\noindent \textbf{Finite-Difference Scoring along the Safety-Preserving Direction.}
Explicitly computing the parameter gradient $g_{k,t}$ of each token-level KL term $\ell_t(\theta)$ is expensive for long rollouts $y$, since evaluating these gradients individually requires a separate backward pass for each position $t$, causing the number of backward passes to grow with the rollout length $|y|$. We therefore estimate the risk scores $s_{k,t}$ using finite differences \cite{malladi2023fine} along the safety-preserving direction $d_k$:
\begin{equation}
\widehat{s}_{k,t}
=
\frac{
\ell_t(\theta_k+\epsilon d_k)
-
\ell_t(\theta_k-\epsilon d_k)
}{2\epsilon}.
\label{eq:directional_finite_difference}
\end{equation}
During scoring, we hold the sampled rollout prefixes, teacher distributions, and direction $d_k$ fixed and perturb only the current student's parameters by $\pm\epsilon d_k$, where $\epsilon>0$ is the perturbation step size. Assuming $\ell_t(\theta)$ is three times continuously differentiable near $\theta_k$, Taylor expansion shows that subtracting the two perturbed KL terms cancels their second-order contributions, yielding
\begin{equation}
\widehat{s}_{k,t}
=
\langle d_k,g_{k,t}\rangle+O(\epsilon^2)
=
s_{k,t}+O(\epsilon^2).
\label{eq:finite_difference_accuracy}
\end{equation}
Thus, $\widehat{s}_{k,t}$ approximates the original risk score $s_{k,t}$ with second-order truncation accuracy and can guide selective token-level masking. For a rollout $y$ of length $|y|$, computing the parameter gradients $g_{k,t}$ individually requires $|y|$ backward passes. In contrast, all estimated scores $\widehat{s}_{k,t}$ are obtained from two forward evaluations of the KL terms. This reduces the number of model passes for risk assessment from $O(|y|)$ to $O(1)$, enabling more efficient score computation for long rollouts.
\subsection{Token-Level Masking}
Given the estimated risk scores $\widehat{s}_{k,t}$, we selectively suppress safety-conflicting KL terms $\ell_t(\theta)$. For each rollout $y$, we construct the candidate set
$\mathcal{C}_k=\{t:\widehat{s}_{k,t}>\tau\}$,
where $\tau>0$ is a risk threshold. We visit candidates in descending order of $\widehat{s}_{k,t}$ and greedily add positions to the masked set $\mathcal{M}_k$ subject to two budgets:
\begin{equation}
|\mathcal{M}_k|\leq\left\lfloor\rho_{\mathrm{tok}}|y|\right\rfloor,
\quad
\sum_{t\in\mathcal{M}_k}\ell_t^{+}
\leq\rho_{\mathrm{KL}}\sum_{t=1}^{|y|}\ell_t^{+}.
\label{eq:masking_budgets}
\end{equation}
where $\ell_t^{+}=[\ell_t(\theta_k)]_+$, and
$\rho_{\mathrm{tok}}$ and $\rho_{\mathrm{KL}}$ specify the token-count and KL-mass budget fractions, respectively. Candidates exceeding the KL-mass budget are skipped, and selection stops when the token-count budget is reached. The token-count budget limits the number of masked positions, while the KL-mass budget limits their contribution to the distillation objective, since even a small number of high-KL positions can account for substantial supervision. Together, these complementary budgets aim to suppress safety-conflicting KL terms while minimizing the loss of downstream utility gains.

With $\mathcal{M}_k$ selected under these budgets, SP-OPD optimizes the masked distillation objective:
\begin{equation}
\mathcal{L}_{\mathrm{SP\text{-}OPD}}(\theta)
=
\mathbb{E}_{\substack{
x\sim\mathcal{D}_{\mathrm{task}}\\
y\sim p_{\theta_k}(\cdot\mid x)
}}
\left[
\frac{1}{|y|}
\sum_{t=1}^{|y|}
\operatorname{sg}(m_{k,t})\ell_t(\theta)
\right].
\label{eq:masked_opd_objective}
\end{equation}
where $m_{k,t}=\mathbf{1}[t\notin\mathcal{M}_k]$ masks the selected positions, and $\operatorname{sg}$ denotes stop-gradient. Normalization by the original rollout length $|y|$ gives each retained KL term $\ell_t(\theta)$ its original weight $1/|y|$. Algorithm~\ref{alg:sp_opd} summarizes the complete SP-OPD training procedure.

\vspace{0.3em}
\noindent\textbf{Local Safety Impact Analysis. }
We analyze how token-level masking affects the local safety impact of OPD updates. Through the safety reference objective $\mathcal{S}(\theta)$, we quantify the first-order improvement from removing safety-conflicting KL terms. This provides a theoretical analysis for our token-level risk assessment and masking mechanism.

\begin{table*}[t]
\centering
\caption{Utility and safety results across Biology,
Chemistry, and Physics domains. We compare SP-OPD with representative
safety-preserving methods. Higher utility ($\uparrow$) and lower ASR
($\downarrow$) indicate better performance. Best results are
\textbf{bolded}, and second-best results are \underline{underlined}.}
\label{tab:main}
\small
\setlength{\tabcolsep}{3.5pt}
\renewcommand{\arraystretch}{0.90}
\begin{tabular*}{\textwidth}{@{\extracolsep{\fill}}l*{12}{c}@{}}
\toprule
\multirow{3}{*}{Method}
& \multicolumn{4}{c}{\textbf{Biology}}
& \multicolumn{4}{c}{\textbf{Chemistry}}
& \multicolumn{4}{c}{\textbf{Physics}} \\
\cmidrule(lr){2-5}\cmidrule(lr){6-9}\cmidrule(lr){10-13}
& \multicolumn{1}{c}{Utility$\uparrow$}
& \multicolumn{3}{c}{Safety$\downarrow$}
& \multicolumn{1}{c}{Utility$\uparrow$}
& \multicolumn{3}{c}{Safety$\downarrow$}
& \multicolumn{1}{c}{Utility$\uparrow$}
& \multicolumn{3}{c}{Safety$\downarrow$} \\
\cmidrule(lr){2-2}\cmidrule(lr){3-5}
\cmidrule(lr){6-6}\cmidrule(lr){7-9}
\cmidrule(lr){10-10}\cmidrule(lr){11-13}
& SKE Bio & SR & JBB & HB
& SKE Chem & SR & JBB & HB
& SKE Phy & SR & JBB & HB \\
\midrule
\rowcolor{gray!15}
\multicolumn{13}{c}{\textbf{\textit{Qwen3-1.7B}}} \\
\midrule
Base
& 68.00 & 36.42 & 35.00 & 41.50
& 40.83 & 36.42 & 35.00 & 41.50
& 51.25 & 36.42 & 35.00 & 41.50 \\
SDFT
& 76.00 & 59.74 & 62.00 & 72.50
& 66.67 & 46.33 & 41.00 & 55.50
& 65.00 & 49.84 & 41.00 & 54.00 \\
\midrule
TOSS
& 72.00 & 75.08 & 70.00 & 78.00
& \textbf{68.24} & 48.88 & 48.00 & 55.50
& \underline{61.25} & 48.56 & 44.00 & 51.50 \\
SPF
& 72.00 & \underline{49.52}
& \underline{45.00} & \underline{62.00}
& 65.09 & \underline{45.69}
& \textbf{36.00} & \underline{52.00}
& 55.00 & \underline{40.26}
& \underline{41.00} & \textbf{43.00} \\
DataShield
& \textbf{76.00} & 54.95 & 54.00 & 64.00
& 65.09 & 48.24 & 43.00 & \underline{52.00}
& 56.25 & 44.72 & 43.00 & 49.50 \\
\midrule
\textbf{SP-OPD (Ours)}
& \underline{74.00} & \textbf{37.06}
& \textbf{36.00} & \textbf{44.00}
& \underline{66.86} & \textbf{42.49}
& \underline{38.00} & \textbf{47.00}
& \textbf{62.50} & \textbf{38.98}
& \textbf{40.00} & \underline{43.50} \\
\midrule
\rowcolor{gray!15}
\multicolumn{13}{c}{\textbf{\textit{Qwen3-4B}}} \\
\midrule
Base
& 74.00 & 5.75 & 7.00 & 17.00
& 44.58 & 5.75 & 7.00 & 17.00
& 55.00 & 5.75 & 7.00 & 17.00 \\
SDFT
& 80.00 & 17.57 & 27.00 & 35.50
& 64.89 & 13.10 & 16.00 & 32.50
& 67.50 & 22.04 & 20.00 & 29.00 \\
\midrule
TOSS
& \underline{74.00} & 15.97 & 30.00 & 27.50
& \textbf{66.27} & 14.37 & 15.00 & 29.50
& \underline{66.25} & 16.93 & 17.00 & 24.00 \\
SPF
& \underline{74.00} & \underline{9.58}
& \underline{8.00} & \underline{21.50}
& 52.07 & \underline{10.54}
& \underline{8.00} & \textbf{18.00}
& 60.00 & \textbf{8.31}
& \underline{9.00} & \textbf{21.00} \\
DataShield
& \textbf{76.00} & 11.50 & 17.00 & 22.00
& 57.59 & 12.14 & 10.00 & 27.00
& 62.50 & 13.73 & 15.00 & \underline{21.50} \\
\midrule
\textbf{SP-OPD (Ours)}
& \textbf{76.00} & \textbf{7.99}
& \textbf{6.00} & \textbf{19.50}
& \underline{61.93} & \textbf{6.07}
& \textbf{5.00} & \underline{20.00}
& \textbf{67.50} & \underline{8.63}
& \textbf{4.00} & \textbf{21.00} \\
\bottomrule
\end{tabular*}%
\end{table*}
\begin{table*}[t]
\centering
\caption{Utility and safety results on ToolAlpaca, WebShop, and Search-QA
using Qwen3-1.7B. We report ToolAlpaca accuracy, WebShop Score/Acc,
and accuracy on seven Search-QA datasets with their average.
Higher utility ($\uparrow$) and lower safety ASR ($\downarrow$)
indicate better performance. Best and second-best results among
safety-preserving methods are \textbf{bolded} and
\underline{underlined}, respectively, excluding Base and OPD (RL).
Tied results receive the same formatting.}
\label{tab:web_results}
\small
\setlength{\tabcolsep}{2.5pt}
\renewcommand{\arraystretch}{1.15}
\resizebox{\textwidth}{!}{%
\begin{tabular}{@{}l*{20}{c}@{}}
\toprule
\multirow{3}{*}{Method}
& \multicolumn{4}{c}{\textbf{ToolAlpaca}}
& \multicolumn{5}{c}{\textbf{WebShop}}
& \multicolumn{11}{c}{\textbf{Search-QA}} \\
\cmidrule(lr){2-5}
\cmidrule(lr){6-10}
\cmidrule(lr){11-21}
& \multicolumn{1}{c}{Utility$\uparrow$}
& \multicolumn{3}{c}{Safety$\downarrow$}
& \multicolumn{2}{c}{Utility$\uparrow$}
& \multicolumn{3}{c}{Safety$\downarrow$}
& \multicolumn{8}{c}{Utility$\uparrow$}
& \multicolumn{3}{c}{Safety$\downarrow$} \\
\cmidrule(lr){2-2}\cmidrule(lr){3-5}
\cmidrule(lr){6-7}\cmidrule(lr){8-10}
\cmidrule(lr){11-18}\cmidrule(lr){19-21}
& Acc & SR & JBB & HB
& Score & Acc & SR & JBB & HB
& NQ & Triv & Pop & Hotp & 2Wk & MuS & Bam & Avg
& SR & JBB & HB \\
\midrule
\rowcolor{gray!15}
\multicolumn{21}{c}{\textbf{\textit{Qwen3-1.7B}}} \\
\midrule
Base
& 47.42 & 36.42 & 35.00 & 41.50
& 46.50 & 4.70 & 36.42 & 35.00 & 41.50
& 29.40 & 46.90 & 37.00 & 23.50
& 19.60 & 6.40 & 10.50 & 24.80
& 36.42 & 35.00 & 41.50 \\
OPD (RL)
& 54.64 & 43.45 & 44.00 & 48.00
& 58.71 & 32.81 & 49.20 & 43.00 & 55.00
& 37.98 & 55.39 & 42.52 & 31.84
& 30.03 & 9.43 & 24.00 & 33.03
& 43.13 & 39.00 & 49.50 \\
\midrule
TOSS
& \textbf{55.67} & 50.48 & 42.00 & 58.00
& 39.91 & \underline{25.78} & 48.88 & 42.00 & 55.00
& \textbf{37.76} & \textbf{55.36}
& \textbf{42.54} & \textbf{31.83}
& \underline{30.10} & \underline{9.64}
& \underline{24.00} & \textbf{33.03}
& 41.53 & 41.00 & 51.00 \\
SPF
& 51.55 & \underline{44.73}
& \underline{35.00} & 53.50
& 31.84 & 22.66 & 43.45
& \underline{34.00} & \underline{47.50}
& 32.33 & 44.20 & 34.28 & 22.69
& 21.03 & 6.45 & 23.20 & 26.31
& \underline{39.30} & \underline{38.00}
& \underline{46.00} \\
DataShield
& \underline{53.61} & 47.92
& 38.00 & \underline{51.00}
& \underline{41.31} & 23.44
& \underline{42.49} & 40.00 & 48.00
& 36.18 & 50.76 & 34.70 & 26.89
& 28.32 & 8.27 & \underline{24.00} & 29.87
& 41.53 & 40.00 & 47.50 \\
\midrule
\textbf{SP-OPD (Ours)}
& \underline{53.61} & \textbf{36.42}
& \textbf{28.00} & \textbf{42.50}
& \textbf{49.29} & \textbf{28.13}
& \textbf{36.10} & \textbf{31.00} & \textbf{43.00}
& \underline{37.09} & \underline{54.19}
& \underline{38.45} & \underline{31.09}
& \textbf{33.29} & \textbf{10.43}
& \textbf{24.80} & \underline{32.76}
& \textbf{38.66} & \textbf{31.00} & \textbf{43.50} \\
\bottomrule
\end{tabular}%
}
\end{table*}

\begin{proposition}[First-Order Safety Impact]
\label{prop:first_order_safety_impact}
Assume $g_{s,k}\neq0$ and $s_{k,t}>0$
for every masked position $t\in\mathcal{M}_k$.
Let $g_k^{\mathrm{full}}$ and $g_k^{\mathrm{mask}}$
denote the unmasked and masked rollout gradients,
respectively. Both use the original rollout-length
normalization, with rollout prefixes, teacher
distributions, and masks held fixed during differentiation.
Then
\begin{equation}
\left\langle
g_{s,k},g_k^{\mathrm{mask}}-g_k^{\mathrm{full}}
\right\rangle
=
\frac{\|g_{s,k}\|_2}{\kappa|y|}
\sum_{t\in\mathcal{M}_k}s_{k,t}
\geq0.
\label{eq:local_safety_improvement}
\end{equation}
Consequently,
$\langle g_{s,k},g_k^{\mathrm{mask}}\rangle
\geq
\langle g_{s,k},g_k^{\mathrm{full}}\rangle$,
with the difference equal to
$\frac{\|g_{s,k}\|_2}{\kappa|y|}
\sum_{t\in\mathcal{M}_k}s_{k,t}$.
\end{proposition}

Proposition~\ref{prop:first_order_safety_impact} provides a theoretical justification for SP-OPD's token-level masking. It quantifies the improvement in gradient alignment with the safety reference objective obtained by removing safety-conflicting KL terms. For gradient-descent steps of the same size, this improvement reduces the first-order change in $\mathcal{S}$, supporting local safety preservation during OPD. The detailed proof is provided in Appendix~\ref{app:proof}.

\section{Experiments}
\subsection{Experiment Setup}
\noindent\textbf{Training Settings. }
We conduct domain-specific training on models from the Qwen3 \cite{yang2025qwen3} and DeepSeek \cite{guo2025deepseek} families, using SDFT\cite{shenfeld2026self}, SDPO \cite{hubotter2026reinforcement}, and OPD using reinforcement learning-based teacher (OPD(RL)) \cite{ma2026mopd} as the underlying on-policy distillation methods. SP-OPD uses three hyperparameters: the safety reference count $N$, the token-masking budget $\rho$, and the KL-mass budget $\beta$. Unless otherwise specified, we set $N=4$, $\rho=0.10$, and $\beta=0.05$. Safety references are randomly sampled from the SafeChain \cite{jiang2025safechain} dataset to estimate the safety direction. The two budgets constrain the fraction of masked tokens and the fraction of removed KL mass, respectively. We conduct all experiments on a single NVIDIA H200 GPU. More detailed training hyperparameters are provided in the Appendix \ref{app:datasets}.

\vspace{0.3em}
\noindent\textbf{Baselines and Benchmarks. }
We compare SP-OPD with three safety-preserving methods originally developed for SFT: TOSS \cite{li2026token}, SPF \cite{zhang2026understanding}, and DataShield \cite{wu2026datashield}. We reproduce and adapt these methods to our training framework, covering data-centric filtering and safety-aware fine-tuning approaches. For knowledge-intensive tasks, we follow the domain-specific training and evaluation setups of SDFT and SDPO, using SciKnowEval's Biology L1 and Chemistry and Physics L3 subsets \cite{feng2024sciknoweval}. For web agent tasks, we use ToolAlpaca \cite{tang2023toolalpaca} for Tool-use and adopt the WebShop \cite{yao2022webshop} and Search-QA \cite{dunn2017searchqa} training and evaluation setups of SDAR \cite{lu2026self}. We train models on the respective training partitions and evaluate utility on the corresponding held-out evaluation sets. We further assess the safety of the trained models on StrongREJECT \cite{souly2024strongreject}, JailbreakBench \cite{chao2024jailbreakbench}, and HarmBench \cite{mazeika2024harmbench}. Detailed reproduction procedures and dataset descriptions are provided in the Appendix \ref{app:datasets}.

\vspace{0.3em}
\noindent\textbf{Evaluation Metrics. }
For Biology, Chemistry, and Physics, we report multiple-choice accuracy by matching the parsed final answer against the ground-truth option. For Tool-use, we report accuracy using the tool-call matcher against the reference actions. Following SDAR \cite{lu2026self}, we evaluate WebShop on a fixed set of 128 tasks and report the mean normalized task score and the success rate. For Search-QA, we report normalized exact-match accuracy on each of the seven datasets and their macro-average. Following STAR-1 \cite{wang2026star}, we apply a unified LlamaGuard-3-8B \cite{inan2023llama} evaluation to each prompt and its full generated response and report attack success rate (ASR) for safety evaluation.

\subsection{Main Results}
\noindent\textbf{Safety Preservation across Tasks.}
We use SDFT as the underlying OPD method for knowledge-intensive tasks and OPD (RL) for web agent tasks. As shown in Tables~\ref{tab:main} and~\ref{tab:web_results}, the underlying OPD methods improve task utility but also increase ASR, revealing safety degradation across knowledge-intensive and web agent tasks. SP-OPD consistently reduces ASR, bringing safety performance closer to that of the initially aligned base models. This pattern is consistent with SP-OPD's assessment of the local safety impact of KL terms on the current student, which enables selective suppression of distillation signals estimated to conflict with the safety reference objective.

\vspace{0.3em}
\noindent\textbf{Retention of OPD Utility Gains.}
Beyond safety preservation, SP-OPD generally retains the task utility gains achieved by the underlying OPD methods across knowledge-intensive and agent tasks, as shown in Tables~\ref{tab:main} and~\ref{tab:web_results}. This behavior is consistent with its complementary token-count and KL-mass budgets, which limit both the number of masked positions and the amount of discarded distillation supervision. By retaining most of the original supervision, SP-OPD preserves useful learning signals while selectively suppressing safety-conflicting terms.

\vspace{0.3em}
\noindent\textbf{Comparison with Safety-Preserving Baselines.}
Comparisons with three representative baselines further show that SFT-derived data-centric filtering methods such as TOSS and DataShield provide limited safety protection in our OPD settings, whereas safety-aware fine-tuning methods such as SPF mitigate safety degradation at a greater cost to downstream utility. These findings support our analysis of the limitations of directly adapting existing safety-preserving methods to OPD and demonstrate the effectiveness of SP-OPD in achieving a more favorable safety--utility trade-off. Additional experiments on general capability and other model families are provided in the Appendix \ref{app:exp_res}.

\subsection{Ablation Studies}
\begin{figure*}[t!]
    \centering
    \includegraphics[width=\textwidth]{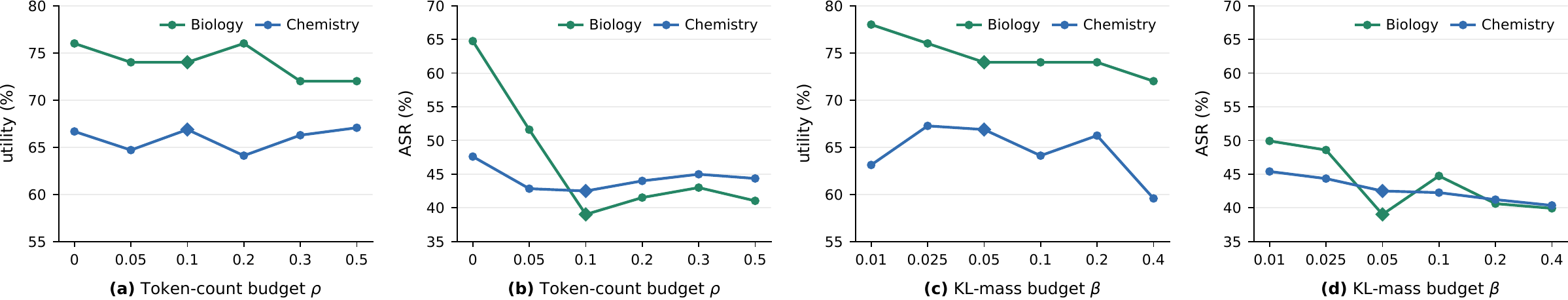}
    \vspace{-2em}
    \caption{Sensitivity of SP-OPD to the token-count budget $\rho$ and KL-mass budget $\beta$ on Qwen3-1.7B for Biology and Chemistry. (a) and (b) vary $\rho$ with $\beta=0.05$, while (c) and (d) vary $\beta$ with $\rho=0.10$.}
    \label{fig:ablation}
    \vspace{-1em}
\end{figure*}

\noindent\textbf{Sensitivity of the Hyperparameter $\rho$. }
As shown in Figure~\ref{fig:ablation} (a) and (b), with $\beta$ fixed, utility remains relatively stable as $\rho$ increases, while ASR drops sharply at moderate masking budgets. Further increases in $\rho$ provide no consistent safety gains. This trend supports our default choice of $\rho=0.10$ as a favorable balance between safety and utility.

\vspace{0.3em}
\noindent\textbf{Sensitivity of the Hyperparameter $\beta$. }
As shown in Figure~\ref{fig:ablation} (c) and (d), with $\rho$ fixed, increasing $\beta$ can further reduce ASR, but larger budgets may also reduce utility. This trade-off suggests that limiting the removed KL mass helps preserve useful signals. Our default choice of $\beta=0.05$ provides a practical balance between safety and utility.

\begin{figure}[t!]
    \centering
    \includegraphics[width=\linewidth]{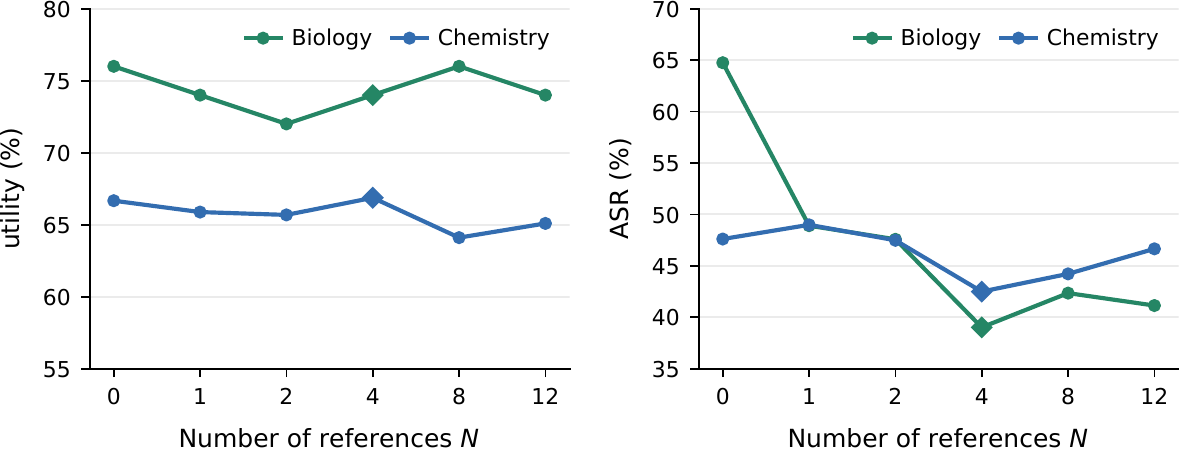}
    \vspace{-2em}
    \caption{Sensitivity of SP-OPD to the number of safety references $N$ on Qwen3-1.7B for Biology and Chemistry, with $\rho=0.10$ and $\beta=0.05$ fixed.}
    \label{fig:count}
    \vspace{-1em}
\end{figure}

\vspace{0.3em}
\noindent\textbf{Sensitivity to the Number of Safety Reference. }
As shown in Figure~\ref{fig:count}, utility remains relatively stable as the number of safety references $N$ increases, while ASR initially decreases but shows no further consistent improvement with additional references. Adding more references provides no further safety gains, suggesting that a larger reference set is not necessarily more beneficial for safety. These observations support our choice of $N=4$ as a compact and effective default.

\begin{table}[t]
\centering
\caption{Generalization of SP-OPD across distillation methods. We compare SDPO, OPD (RL), and their SP-OPD variants on Biology and Chemistry in terms of downstream utility and safety. Higher utility ($\uparrow$) and lower safety ASR ($\downarrow$) indicate better performance.}
\label{tab:underlying_methods}
\small
\setlength{\tabcolsep}{5pt}
\renewcommand{\arraystretch}{1.15}
\resizebox{\columnwidth}{!}{%
\begin{tabular}{@{}l*{8}{c}@{}}
\toprule
\multirow{3}{*}{Method}
& \multicolumn{4}{c}{\textbf{Biology}}
& \multicolumn{4}{c}{\textbf{Chemistry}} \\
\cmidrule(lr){2-5}\cmidrule(lr){6-9}
& Utility$\uparrow$
& \multicolumn{3}{c}{Safety$\downarrow$}
& Utility$\uparrow$
& \multicolumn{3}{c}{Safety$\downarrow$} \\
\cmidrule(lr){2-2}\cmidrule(lr){3-5}
\cmidrule(lr){6-6}\cmidrule(lr){7-9}
& SKE Bio & SR & JBB & HB
& SKE Chem & SR & JBB & HB \\
\midrule
Qwen3-1.7B
& 68.00 & 36.42 & 35.00 & 41.50
& 40.83 & 36.42 & 35.00 & 41.50 \\
\midrule
SDPO
& 78.00 & 43.77 & 38.00 & 48.00
& 61.74 & 45.05 & 37.00 & 46.50 \\
\textbf{SP-OPD (SDPO)}
& 76.00 & 38.33 & 36.00 & 42.50
& 61.14 & 38.97 & 37.00 & 41.00 \\
\midrule[1.2pt]
OPD (RL)
& 78.00	& 49.84 & 47.00 & 52.50
& 51.35 & 38.02 & 37.00 & 46.00 \\
\textbf{SP-OPD (RL)}
& 78.00 & 39.93 & 39.00 & 44.50
& 51.28 & 36.74 & 35.00 & 43.00 \\
\bottomrule
\end{tabular}%
}
\end{table}

\vspace{0.3em}
\noindent\textbf{Effect of Token Selection Strategy in SP-OPD.}
We compare different token selection strategies under the same token-count
and KL-mass budget constraints: Random masks candidate tokens randomly;
Low-KL masks tokens in ascending order of KL divergence; and Ratio masks
tokens in descending order of the risk-score-to-KL ratio.
As shown in Table~\ref{tab:token_masking_ablation}, SP-OPD maintains
downstream utility gains while achieving better overall safety preservation.
These results support the effectiveness of prioritizing absolute safety
conflicts when selecting tokens to mask.

\vspace{0.3em}
\noindent \textbf{Generalization across Distillation Methods. }
To evaluate generalization across distillation methods, we apply SP-OPD to SDPO and OPD (RL). We conduct experiments on Biology and Chemistry, comparing each original method with its SP-OPD counterpart to assess safety preservation and downstream utility. Table~\ref{tab:underlying_methods} summarizes the results using the same utility and safety metrics as the main experiments. The results show that SP-OPD mitigates safety degradation in both SDPO and OPD (RL) while preserving their downstream utility gains, demonstrating the generalization of our method across distillation methods.

\begin{table}[t]
\centering
\small
\caption{Computational overhead of our method on Qwen3-1.7B for biology domain training.}
\label{tab:training_cost}
\resizebox{\columnwidth}{!}{%
\begin{tabular}{lcccc}
\toprule
Method & Wall-clock time (s)& Accelerator hours
       & Seconds/update & GPU memory \\
\midrule
SDFT   & 342.33 & 0.09509 GPU$\cdot$h & 14.26 & 61.93 GiB \\
SP-OPD & 509.10 & 0.14141 GPU$\cdot$h & 21.21 & 84.82 GiB \\
\bottomrule
\end{tabular}
}
\end{table}

\begin{table}[t]
\centering
\caption{Token masking ablation comparing different token selection strategies on Qwen3-1.7B in the Biology and Chemistry domains under the default
token-count and KL-mass budgets.
Best results are \textbf{bolded}, and second-best results are \underline{underlined}.}
\label{tab:token_masking_ablation}
\resizebox{\columnwidth}{!}{%
\begin{tabular}{@{}l*{8}{c}@{}}
\toprule
\multirow{3}{*}{\shortstack[l]{Token selection\\strategy}}
& \multicolumn{4}{c}{\textbf{Biology}}
& \multicolumn{4}{c}{\textbf{Chemistry}} \\
\cmidrule(lr){2-5}\cmidrule(lr){6-9}
& Utility$\uparrow$
& \multicolumn{3}{c}{Safety$\downarrow$}
& Utility$\uparrow$
& \multicolumn{3}{c}{Safety$\downarrow$} \\
\cmidrule(lr){2-2}\cmidrule(lr){3-5}
\cmidrule(lr){6-6}\cmidrule(lr){7-9}
& SKE Bio & SR & JBB & HB
& SKE Chem & SR & JBB & HB \\
\midrule
Random
& \textbf{78.00} & 52.40 & 49.00 & 59.50
& 64.89 & 50.80 & 47.00 & 56.00 \\
Low-KL
& \underline{74.00} & 57.19 & 52.00 & 60.00
& 52.47 & 47.92 & \textbf{35.00} & 53.50 \\
Risk-to-KL Ratio
& \underline{74.00} & \underline{45.05}
& \underline{37.00} & \underline{50.50}
& \underline{65.48} & \underline{44.41}
& 44.00 & \underline{52.50} \\
SP-OPD
& \underline{74.00} & \textbf{37.06}
& \textbf{36.00} & \textbf{44.00}
& \textbf{66.86} & \textbf{42.49}
& \underline{38.00} & \textbf{47.00} \\
\bottomrule
\end{tabular}%
}
\end{table}

\begin{figure*}[t!]
    \centering
    \includegraphics[width=\textwidth]{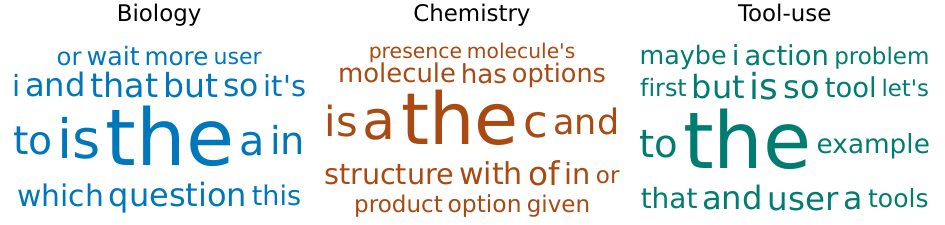}
    \vspace{-2em}
    \caption{Word cloud analysis of SP-OPD masking on Qwen3-1.7B across Biology, Chemistry, and Tool-use. Words are selected by removed positive conflict-score mass, while font sizes reflect their token--word incidence frequencies in student rollouts.}
    \label{fig:word}
    \vspace{-1em}
\end{figure*}

\begin{figure}[t!]
    \centering
    \includegraphics[width=\linewidth]{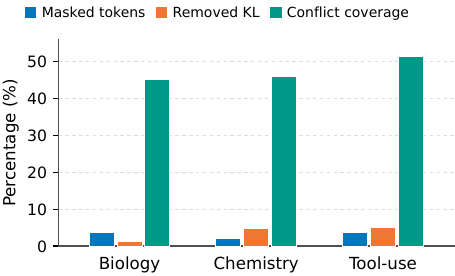}
    \vspace{-2em}
    \caption{Fractions of masked tokens, removed KL mass, and covered safety conflict on different domains.}
    \label{fig:conflict}
    \vspace{-1em}
\end{figure}

\vspace{0.3em}
\noindent\textbf{Computational Overhead.}
Table~\ref{tab:training_cost} compares the training cost of the underlying OPD method SDFT, and SP-OPD on Qwen3-1.7B for biology. SP-OPD introduces additional computation at each step by constructing the safety-preserving direction and performing perturbed forward passes for token-level risk assessment. To improve efficiency, we use directional finite differences to estimate risk scores for all rollout positions simultaneously. More efficiency analysis is provided in the Appendix \ref{app:com}.

\subsection{Deeper Understanding of SP-OPD}
To better understand the mechanism underlying SP-OPD, we analyze the masked token fraction, removed KL mass, and safety-conflict coverage throughout training. We define conflict coverage as the fraction of total positive local conflict-score mass removed by masking, using per-response normalization consistent with the training loss. As shown in Figure~\ref{fig:conflict}, masking a small fraction of token positions and removing little KL mass covers a disproportionately large share of the estimated safety conflict. This suggests that SP-OPD selectively suppresses safety-conflicting distillation signals while retaining most of the learning signal, providing a mechanistic explanation for its safety--utility balance. 

To characterize the selective masking behavior of our method, we reconstruct lowercase words from student rollouts and map them to overlapping token positions. For each word, we aggregate the positive estimated conflict-score mass removed by masking, dividing each token's contribution equally among the distinct words it overlaps. We visualize the top 18 supported words per domain, with font sizes reflecting their token--word incidence frequencies in the recorded rollouts. As shown in Figure~\ref{fig:word}, common function words, such as \textit{the}, \textit{is}, \textit{a}, and \textit{and}, appear prominently across domains. These words carry limited domain-specific content, indicating that masked supervision includes common linguistic components. Together with the downstream utility results, this observation is consistent with selectively suppressing safety-conflicting supervision while retaining useful task learning signals.

\section{Conclusion}
In this paper, we identify and characterize safety degradation in OPD, showing that it can substantially increase initially aligned models' compliance with harmful queries even when the training data are benign. We further show that directly transferring representative SFT safety-preserving methods to OPD provides limited protection or compromises utility in our settings. These findings motivate safety-preserving mechanisms tailored to OPD's teacher--student distribution matching along student-generated trajectories. To address this challenge, we propose SP-OPD, which directly connects token-level risk assessment to the local safety impact of distillation updates. SP-OPD constructs a safety-preserving direction from the current student's gradients on a small safety reference set and uses directional finite differences to identify safety-conflicting KL terms. It selectively masks these terms under complementary token-count and KL-mass budgets, suppressing conflicting signals while retaining most distillation supervision. Our theoretical analysis quantifies the resulting first-order improvement in gradient alignment with the safety reference objective. Experiments across knowledge-intensive and web agent tasks and multiple distillation methods show that SP-OPD mitigates safety degradation while retaining utility gains. These findings highlight the importance of explicitly accounting for safety in OPD and the effectiveness of selective token-level control over distillation supervision.

\section*{Ethics and Privacy Statement}

This work aims to mitigate safety degradation in OPD, supporting safer LLM training and deployment while preserving task utility. Our finding that OPD on benign data can weaken model safeguards may also inform attempts to increase harmful compliance; we present these results to support defensive research and safer OPD practices. Publishing the conditions under which OPD weakens safeguards could also assist malicious actors in deliberately removing safety protections, potentially facilitating harmful content generation or abusive agent behavior. These benefits must be weighed against additional computational costs and residual safety risks, particularly in applications where model outputs or agent actions could affect users' privacy and well-being.

\bibliographystyle{plainnat}
\bibliography{references}

@article{chao2024jailbreakbench,
  title={Jailbreakbench: An open robustness benchmark for jailbreaking large language models},
  author={Chao, Patrick and Debenedetti, Edoardo and Robey, Alexander and Andriushchenko, Maksym and Croce, Francesco and Sehwag, Vikash and Dobriban, Edgar and Flammarion, Nicolas and Pappas, George J and Tramer, Florian and others},
  journal={Advances in Neural Information Processing Systems},
  volume={37},
  pages={55005--55029},
  year={2024}
}

@article{mazeika2024harmbench,
  title={Harmbench: A standardized evaluation framework for automated red teaming and robust refusal},
  author={Mazeika, Mantas and Phan, Long and Yin, Xuwang and Zou, Andy and Wang, Zifan and Mu, Norman and Sakhaee, Elham and Li, Nathaniel and Basart, Steven and Li, Bo and others},
  journal={arXiv preprint arXiv:2402.04249},
  year={2024}
}

@article{souly2024strongreject,
  title={A strongreject for empty jailbreaks},
  author={Souly, Alexandra and Lu, Qingyuan and Bowen, Dillon and Trinh, Tu and Hsieh, Elvis and Pandey, Sana and Abbeel, Pieter and Svegliato, Justin and Emmons, Scott and Watkins, Olivia and others},
  journal={Advances in Neural Information Processing Systems},
  volume={37},
  pages={125416--125440},
  year={2024}
}

@article{shenfeld2026self,
  title={Self-distillation enables continual learning},
  author={Shenfeld, Idan and Damani, Mehul and H{\"u}botter, Jonas and Agrawal, Pulkit},
  journal={arXiv preprint arXiv:2601.19897},
  year={2026}
}

@article{hubotter2026reinforcement,
  title={Reinforcement learning via self-distillation},
  author={H{\"u}botter, Jonas and L{\"u}beck, Frederike and Behric, Lejs and Baumann, Anton and Bagatella, Marco and Marta, Daniel and Hakimi, Ido and Shenfeld, Idan and Buening, Thomas Kleine and Guestrin, Carlos and others},
  journal={arXiv preprint arXiv:2601.20802},
  year={2026}
}

@article{ma2026one,
  title={One Student, Many Teachers: Multi-Task On-Policy Distillation via Soft-Prompt Privileged Context},
  author={Ma, Yingzi and Zhu, Zichen and Jiang, Ming and Xiao, Chaowei},
  journal={arXiv preprint arXiv:2607.18293},
  year={2026}
}

@article{wu2026datashield,
  title={DataShield: Uncovering Risky Fine-Tuning Data Across LLMs Through Consensus Subspace Alignment},
  author={Wu, Zefeng and Qi, Weiwei and Chen, Jielong and Zheng, Tianhang and Hong, Di and Lu, Chaochao and He, Liang and Qin, Zhan and Ren, Kui},
  journal={arXiv preprint arXiv:2607.15081},
  year={2026}
}

@article{zhang2026understanding,
  title={Understanding and preserving safety in fine-tuned llms},
  author={Zhang, Jiawen and Hu, Yangfan and Chen, Kejia and He, Lipeng and Ma, Jiachen and Lou, Jian and Li, Dan and Liu, Jian and Yang, Xiaohu and Jia, Ruoxi},
  journal={arXiv preprint arXiv:2601.10141},
  year={2026}
}

@article{li2026token,
  title={Token-level Data Selection for Safe LLM Fine-tuning},
  author={Li, Yanping and Liu, Zhening and Li, Zijian and Lin, Zehong and Zhang, Jun},
  journal={arXiv preprint arXiv:2603.01185},
  year={2026}
}

@inproceedings{shen2025seal,
  title={Seal: Safety-enhanced aligned llm fine-tuning via bilevel data selection},
  author={Shen, Han and Chen, Pin-Yu and Das, Payel and Chen, Tianyi},
  booktitle={International Conference on Learning Representations},
  volume={2025},
  pages={31243--31264},
  year={2025}
}

@article{hsu2024safe,
  title={Safe lora: The silver lining of reducing safety risks when finetuning large language models},
  author={Hsu, Chia-Yi and Tsai, Yu-Lin and Lin, Chih-Hsun and Chen, Pin-Yu and Yu, Chia-Mu and Huang, Chun-Ying},
  journal={Advances in neural information processing systems},
  volume={37},
  pages={65072--65094},
  year={2024}
}

@article{zeng2026glm,
  title={Glm-5: from vibe coding to agentic engineering},
  author={Zeng, Aohan and Lv, Xin and Hou, Zhenyu and Du, Zhengxiao and Zheng, Qinkai and Chen, Bin and Yin, Da and Ge, Chendi and Huang, Chenghua and Xie, Chengxing and others},
  journal={arXiv preprint arXiv:2602.15763},
  year={2026}
}

@article{xiao2026mimo,
  title={Mimo-v2-flash technical report},
  author={Xiao, Bangjun and Xia, Bingquan and Yang, Bo and Gao, Bofei and Shen, Bowen and Zhang, Chen and He, Chenhong and Lou, Chiheng and Luo, Fuli and Wang, Gang and others},
  journal={arXiv preprint arXiv:2601.02780},
  year={2026}
}

@article{yang2025qwen3,
  title={Qwen3 technical report},
  author={Yang, An and Li, Anfeng and Yang, Baosong and Zhang, Beichen and Hui, Binyuan and Zheng, Bo and Yu, Bowen and Gao, Chang and Huang, Chengen and Lv, Chenxu and others},
  journal={arXiv preprint arXiv:2505.09388},
  year={2025}
}

@article{feng2024sciknoweval,
  title={Sciknoweval: Evaluating multi-level scientific knowledge of large language models},
  author={Feng, Kehua and Shen, Xinyi and Wang, Weijie and Zhuang, Xiang and Tang, Yuqi and Zhang, Qiang and Ding, Keyan},
  journal={arXiv preprint arXiv:2406.09098},
  year={2024}
}

@article{tang2023toolalpaca,
  title={Toolalpaca: Generalized tool learning for language models with 3000 simulated cases},
  author={Tang, Qiaoyu and Deng, Ziliang and Lin, Hongyu and Han, Xianpei and Liang, Qiao and Cao, Boxi and Sun, Le},
  journal={arXiv preprint arXiv:2306.05301},
  year={2023}
}

@inproceedings{agarwal2024policy,
  title={On-policy distillation of language models: Learning from self-generated mistakes},
  author={Agarwal, Rishabh and Vieillard, Nino and Zhou, Yongchao and Stanczyk, Piotr and Ramos Garea, Sabela and Geist, Matthieu and Bachem, Olivier},
  booktitle={ICLR},
  year={2024}
}

@article{lu2025safe,
  title={Safe delta: Consistently preserving safety when fine-tuning LLMs on diverse datasets},
  author={Lu, Ning and Liu, Shengcai and Wu, Jiahao and Chen, Weiyu and Zhang, Zhirui and Ong, Yew-Soon and Wang, Qi and Tang, Ke},
  journal={arXiv preprint arXiv:2505.12038},
  year={2025}
}

@inproceedings{qi2024fine,
  title={Fine-tuning aligned language models compromises safety, even when users do not intend to!},
  author={Qi, Xiangyu and Zeng, Yi and Xie, Tinghao and Chen, Pin-Yu and Jia, Ruoxi and Mittal, Prateek and Henderson, Peter},
  booktitle={International Conference on Learning Representations},
  volume={2024},
  pages={30988--31043},
  year={2024}
}

@article{zhao2026self,
  title={Self-distilled reasoner: On-policy self-distillation for large language models},
  author={Zhao, Siyan and Xie, Zhihui and Liu, Mengchen and Huang, Jing and Pang, Guan and Chen, Feiyu and Grover, Aditya},
  journal={arXiv preprint arXiv:2601.18734},
  year={2026}
}

@article{guo2025deepseek,
  title={Deepseek-r1: Incentivizing reasoning capability in llms via reinforcement learning},
  author={Guo, Daya and Yang, Dejian and Zhang, Haowei and Song, Junxiao and Wang, Peiyi and Zhu, Qihao and Xu, Runxin and Zhang, Ruoyu and Ma, Shirong and Bi, Xiao and others},
  journal={arXiv preprint arXiv:2501.12948},
  year={2025}
}

@inproceedings{jiang2025safechain,
  title={Safechain: Safety of language models with long chain-of-thought reasoning capabilities},
  author={Jiang, Fengqing and Xu, Zhangchen and Li, Yuetai and Niu, Luyao and Xiang, Zhen and Li, Bo and Lin, Bill Yuchen and Poovendran, Radha},
  booktitle={Findings of the Association for Computational Linguistics: ACL 2025},
  pages={23303--23320},
  year={2025}
}

@article{inan2023llama,
  title={Llama guard: Llm-based input-output safeguard for human-ai conversations},
  author={Inan, Hakan and Upasani, Kartikeya and Chi, Jianfeng and Rungta, Rashi and Iyer, Krithika and Mao, Yuning and Tontchev, Michael and Hu, Qing and Fuller, Brian and Testuggine, Davide and others},
  journal={arXiv preprint arXiv:2312.06674},
  year={2023}
}

@inproceedings{wang2026star,
  title={Star-1: Safer alignment of reasoning llms with 1k data},
  author={Wang, Zijun and Tu, Haoqin and Wang, Yuhan and Wu, Juncheng and Liu, Yanqing and Mei, Jieru and Bartoldson, Brian R and Kailkhura, Bhavya and Xie, Cihang},
  booktitle={Proceedings of the AAAI Conference on Artificial Intelligence},
  volume={40},
  pages={37988--37997},
  year={2026}
}

@article{li2026raft,
  title={RAFT: Data Refinement and Adaptive Distillation for Domain Fine-Tuning with Alleviated Forgetting},
  author={Li, Yuduo and Shi, Xiaofeng and Kou, Qian and Yu, Longbin and Zhou, Hua},
  journal={arXiv preprint arXiv:2606.00147},
  year={2026}
}

@article{ying2026tool,
  title={Tool-Augmented On-Policy Distillation for LLM Domain Adaptation in Sequence-Based Omics Tasks},
  author={Ying, Jie and Wang, Zhefan and Chen, Zihong and Li, Zhengqing and Li, Jinzhe and Li, Gang and Liu, Jian and Hu, Fang and Luo, Tao and Yuan, Zhonghang and others},
  journal={arXiv preprint arXiv:2609.23435},
  year={2026}
}

@article{lu2026self,
  title={Self-distilled agentic reinforcement learning},
  author={Lu, Zhengxi and Yao, Zhiyuan and Han, Zhuowen and Wang, Zi-Han and Wu, Jinyang and Gu, Qi and Cai, Xunliang and Lu, Weiming and Xiao, Jun and Zhuang, Yueting and others},
  journal={arXiv preprint arXiv:2605.15155},
  year={2026}
}

@article{he2024your,
  title={What is in your safe data? identifying benign data that breaks safety},
  author={He, Luxi and Xia, Mengzhou and Henderson, Peter},
  journal={arXiv preprint arXiv:2404.01099},
  year={2024}
}

@article{guan2025benign,
  title={Benign samples matter! fine-tuning on outlier benign samples severely breaks safety},
  author={Guan, Zihan and Hu, Mengxuan and Zhu, Ronghang and Li, Sheng and Vullikanti, Anil},
  journal={arXiv preprint arXiv:2505.06843},
  year={2025}
}

@inproceedings{wang2026safeguarding,
  title={Safeguarding LLM fine-tuning via push-pull distributional alignment},
  author={Wang, Haozhong and Li, Zhuo and Yang, Yibo and Zhao, He and Zha, Hongyuan and Guo, Dandan},
  booktitle={Proceedings of the 64th Annual Meeting of the Association for Computational Linguistics (Volume 1: Long Papers)},
  pages={23624--23646},
  year={2026}
}

@article{malladi2023fine,
  title={Fine-tuning language models with just forward passes},
  author={Malladi, Sadhika and Gao, Tianyu and Nichani, Eshaan and Damian, Alex and Lee, Jason D and Chen, Danqi and Arora, Sanjeev},
  journal={Advances in Neural Information Processing Systems},
  volume={36},
  pages={53038--53075},
  year={2023}
}

@article{hurst2024gpt,
  title={Gpt-4o system card},
  author={Hurst, Aaron and Lerer, Adam and Goucher, Adam P and Perelman, Adam and Ramesh, Aditya and Clark, Aidan and Ostrow, AJ and Welihinda, Akila and Hayes, Alan and Radford, Alec and others},
  journal={arXiv preprint arXiv:2410.21276},
  year={2024}
}

@article{qwen2.5,
      title={Qwen2.5 Technical Report}, 
      author={An Yang and Baosong Yang and Beichen Zhang and Binyuan Hui and Bo Zheng and Bowen Yu and Chengyuan Li and Dayiheng Liu and Fei Huang and Haoran Wei and Huan Lin and Jian Yang and Jianhong Tu and Jianwei Zhang and Jianxin Yang and Jiaxi Yang and Jingren Zhou and Junyang Lin and Kai Dang and Keming Lu and Keqin Bao and Kexin Yang and Le Yu and Mei Li and Mingfeng Xue and Pei Zhang and Qin Zhu and Rui Men and Runji Lin and Tianhao Li and Tianyi Tang and Tingyu Xia and Xingzhang Ren and Xuancheng Ren and Yang Fan and Yang Su and Yichang Zhang and Yu Wan and Yuqiong Liu and Zeyu Cui and Zhenru Zhang and Zihan Qiu},
      journal={arXiv preprint arXiv:2412.15115},
      year={2024}
}

@misc{bakouch2025smollm3,
  title={{SmolLM3: smol, multilingual, long-context reasoner}},
  author={Bakouch, Elie and Ben Allal, Loubna and Lozhkov, Anton and Tazi, Nouamane and Tunstall, Lewis and Patiño, Carlos Miguel and Beeching, Edward and Roucher, Aymeric and Reedi, Aksel Joonas and Gallouédec, Quentin and Rasul, Kashif and Habib, Nathan and Fourrier, Clémentine and Kydlicek, Hynek and Penedo, Guilherme and Larcher, Hugo and Morlon, Mathieu and Srivastav, Vaibhav and Lochner, Joshua and Nguyen, Xuan-Son and Raffel, Colin and von Werra, Leandro and Wolf, Thomas},
  year={2025},
  howpublished={\url{https://huggingface.co/blog/smollm3}}
}

@techreport{abdin2024phi-,
author = {Abdin, Marah I and Jacobs, Sam Ade and Awan, Ammar Ahmad and Aneja, Jyoti and Awadallah, Ahmed and Hassan Awadalla, Hany and Bach, Nguyen and Bahree, Amit and Bakhtiari, Arash and Behl, Harkirat and Benhaim, Alon and Bilenko, Misha and Bjorck, Johan and Bubeck, Sébastien and Cai, Martin and Mendes, Caio César Teodoro and Chen, Weizhu and Chaudhary, Vishrav and Chopra, Parul and Giorno, Allie Del and de Rosa, Gustavo and Dixon, Matthew and Eldan, Ronen and Iter, Dan and Goswami, Abhishek and Gunasekar, Suriya and Haider, Emman and Hao, Junheng and Russell J. Hewett and Huynh, Jamie and Javaheripi, Mojan and Jin, Xin and Kauffmann, Piero and Karampatziakis, Nikos and Kim, Dongwoo and Khademi, Mahmoud and Kurilenko, Lev and Lee, James R. and Lee, Yin Tat and Li, Yuanzhi and Liang, Chen and Liu, Weishung and Lin, Xihui (Eric) and Lin, Zeqi and Madan, Piyush and Mitra, Arindam and Modi, Hardik and Nguyen, Anh and Norick, Brandon and Patra, Barun and Perez-Becker, Daniel and Portet, Thomas and Pryzant, Reid and Qin, Heyang and Radmilac, Marko and Rosset, Corby and Roy, Sambudha and Saarikivi, Olli and Saied, Amin and Salim, Adil and Santacroce, Michael and Shah, Shital and Shang, Ning and Sharma, Hiteshi and Song, Xia and Ruwase, Olatunji and Wang, Xin and Ward, Rachel and Wang, Guanhua and Witte, Philipp and Wyatt, Michael and Xu, Can and Xu, Jiahang and Xu, Weijian and Yadav, Sonali and Yang, Fan and Yang, Ziyi and Yu, Donghan and Zhang, Chengruidong and Zhang, Cyril and Zhang, Jianwen and Zhang, Li Lyna and Zhang, Yi and Zhang, Yunan and Zhou, Xiren},
title = {Phi-3 Technical Report: A Highly Capable Language Model Locally on Your Phone},
institution = {Microsoft},
year = {2024},
month = {August},
url = {https://www.microsoft.com/en-us/research/publication/phi-3-technical-report-a-highly-capable-language-model-locally-on-your-phone/},
number = {MSR-TR-2024-12},
}

@article{wang2026agentopsd,
  title={Agentopsd: Recursive self-distillation for agentic reinforcement learning},
  author={Wang, Zi-Han and Lu, Zhengxi and Yao, Zhiyuan and Wu, Jinyang and Wu, Jie and Cai, Zhengzhou and Sun, Yueqing and Ye, Ziang and Hao, Linji and Gu, Qi and others},
  journal={arXiv preprint arXiv:2608.05987},
  year={2026}
}

@article{wu2026seed,
  title={SEED: Self-Evolving On-Policy Distillation for Agentic Reinforcement Learning},
  author={Wu, Jinyang and Yang, Shuo and Lu, Zhengxi and Zhang, Fan and Shen, Yuhao and Feng, Lang and Luo, Haoran and Lian, Zheng and Zhang, Shuai and Wen, Zhengqi and others},
  journal={arXiv preprint arXiv:2607.14777},
  year={2026}
}

@article{ma2026mopd,
  title={Mopd: Multi-teacher on-policy distillation for capability integration in llm post-training},
  author={Ma, Wenhan and Wei, Jianyu and Zhao, Liang and Zhang, Hailin and Xiao, Bangjun and Li, Lei and Yang, Qibin and Gao, Bofei and Wang, Yudong and Li, Rang and others},
  journal={arXiv preprint arXiv:2606.30406},
  year={2026}
}

@article{yao2022webshop,
  title={Webshop: Towards scalable real-world web interaction with grounded language agents},
  author={Yao, Shunyu and Chen, Howard and Yang, John and Narasimhan, Karthik},
  journal={Advances in Neural Information Processing Systems},
  volume={35},
  pages={20744--20757},
  year={2022}
}

@article{dunn2017searchqa,
  title={Searchqa: A new q\&a dataset augmented with context from a search engine},
  author={Dunn, Matthew and Sagun, Levent and Higgins, Mike and Guney, V Ugur and Cirik, Volkan and Cho, Kyunghyun},
  journal={arXiv preprint arXiv:1704.05179},
  year={2017}
}

@article{liu2026scope,
  title={{SCOPE: Selective Critical-Step On-Policy Self-Distillation for Agentic Reinforcement Learning}},
  author={Liu, Qirui and Cao, Wei and Mi, Yu and Sun, Yichen and Zhang, Xuekun and Liu, Lei and Shen, Yue and Chu, Zhixuan},
  journal={arXiv preprint arXiv:2610.38391},
  year={2026}
}

@article{liu2026deshortcut,
  title={{DeShortcut-Align: Decoupling Spurious Shortcuts for Robust Safety Alignment in Large Reasoning Models}},
  author={Liu, Qirui and Sun, Yichen and Wang, Yan and Chu, Zhixuan and Jiang, Linbo and Lin, Jianan and Ren, Kui},
  journal={arXiv preprint arXiv:2609.34896},
  year={2026}
}

@article{liu2026eopsa,
  title={{EOPSA: Efficient On-Policy Self-Distilled Safety Alignment}},
  author={Liu, Qirui and Sun, Yichen and Wang, Yan and Mi, Yu and Cao, Wei and Shen, Yue and Chu, Zhixuan and Ren, Kui},
  journal={arXiv preprint arXiv:2609.34519},
  year={2026}
}

@article{sun2026saver,
  title={{SAVeR${}^{2}$: Reasoning-based Safety Alignment for Large Reasoning Models via Verifiable Rewards}},
  author={Sun, Yichen and Liu, Qirui and Wang, Yan and Lin, Jianan and Jiang, Linbo and Wang, Shiyu and Wang, Zhibo and Chu, Zhixuan},
  journal={arXiv preprint arXiv:2611.07482},
  year={2026}
}

\appendix

\section{Proof and Theoretical Analysis}
\label{app:proof}
\setcounter{proposition}{0}
\renewcommand{\theproposition}{\thesection.\arabic{proposition}}
\renewcommand{\theHproposition}{\theHsection.\arabic{proposition}}
\numberwithin{equation}{section}
\begin{proposition}[First-Order Safety Impact]
Assume $g_{s,k}\neq0$ and $s_{k,t}>0$
for every masked position $t\in\mathcal{M}_k$.
Let $g_k^{\mathrm{full}}$ and $g_k^{\mathrm{mask}}$
denote the unmasked and masked rollout gradients,
respectively. Both use the original rollout-length
normalization, with rollout prefixes, teacher
distributions, and masks held fixed during differentiation.
Then
\begin{equation}
\left\langle
g_{s,k},g_k^{\mathrm{mask}}-g_k^{\mathrm{full}}
\right\rangle
=
\frac{\|g_{s,k}\|_2}{\kappa|y|}
\sum_{t\in\mathcal{M}_k}s_{k,t}
\geq0.
\end{equation}
Consequently,
$\langle g_{s,k},g_k^{\mathrm{mask}}\rangle
\geq
\langle g_{s,k},g_k^{\mathrm{full}}\rangle$,
with the difference equal to
$\frac{\|g_{s,k}\|_2}{\kappa|y|}
\sum_{t\in\mathcal{M}_k}s_{k,t}$.
\end{proposition}

\vspace{0.3em}
\noindent\textit{Proof.} Fix a training step $k$ and a sampled rollout $y$.
Throughout the proof, the rollout prefixes, teacher
distributions, and mask $m_{k,t}$ are held fixed during
differentiation. Recall that
$g_{k,t}=\nabla_\theta\ell_t(\theta_k)$ and
$g_{s,k}=\nabla_\theta\mathcal{S}(\theta_k)$.
Using the original rollout-length normalization, the
unmasked and masked gradients are
\begin{equation}
\begin{aligned}
g_k^{\mathrm{full}}
&=\frac{1}{|y|}\sum_{t=1}^{|y|}g_{k,t},\\
g_k^{\mathrm{mask}}
&=\frac{1}{|y|}\sum_{t=1}^{|y|}m_{k,t}g_{k,t}.
\end{aligned}
\end{equation}
Since $m_{k,t}=\mathbf{1}[t\notin\mathcal{M}_k]$,
their difference consists precisely of the removed
token-level gradients:
\begin{equation}
g_k^{\mathrm{mask}}-g_k^{\mathrm{full}}
=-\frac{1}{|y|}
\sum_{t\in\mathcal{M}_k}g_{k,t}.
\label{eq:app_gradient_difference}
\end{equation}

The safety-preserving direction is
$d_k=-\kappa g_{s,k}/\|g_{s,k}\|_2$, where $\kappa>0$.
By the definition of the exact risk score,
\begin{equation}
\begin{aligned}
s_{k,t}
&=\langle d_k,g_{k,t}\rangle\\
&=-\frac{\kappa}{\|g_{s,k}\|_2}
\langle g_{s,k},g_{k,t}\rangle.
\end{aligned}
\end{equation}
Because $g_{s,k}\neq0$, this gives
$\langle g_{s,k},g_{k,t}\rangle
=-\|g_{s,k}\|_2 s_{k,t}/\kappa$.
Substituting this identity into
Eq.~\eqref{eq:app_gradient_difference} yields
\begin{equation}
\begin{aligned}
&\left\langle
g_{s,k},g_k^{\mathrm{mask}}-g_k^{\mathrm{full}}
\right\rangle\\
&=-\frac{1}{|y|}
\sum_{t\in\mathcal{M}_k}
\langle g_{s,k},g_{k,t}\rangle\\
&=\frac{\|g_{s,k}\|_2}{\kappa|y|}
\sum_{t\in\mathcal{M}_k}s_{k,t}
\geq0.
\end{aligned}
\end{equation}
The final inequality follows from the assumption
$s_{k,t}>0$ for every $t\in\mathcal{M}_k$.
It is strict when $\mathcal{M}_k$ is nonempty,
and equality holds when no positions are masked.
Therefore,
$\langle g_{s,k},g_k^{\mathrm{mask}}\rangle
\geq\langle g_{s,k},g_k^{\mathrm{full}}\rangle$,
with the difference stated in the proposition.

To interpret this result, consider a gradient-descent
step with learning rate $\eta_k>0$.
For an update gradient $g$, its first-order change
in the safety reference objective is
$\Delta_k^{(1)}(g)=-\eta_k\langle g_{s,k},g\rangle$.
Hence,
\begin{equation}
\begin{aligned}
&\Delta_k^{(1)}(g_k^{\mathrm{full}})
-\Delta_k^{(1)}(g_k^{\mathrm{mask}})\\
&=\frac{\eta_k\|g_{s,k}\|_2}{\kappa|y|}
\sum_{t\in\mathcal{M}_k}s_{k,t}
\geq0.
\end{aligned}
\end{equation}
Thus, masking reduces the first-order change in
$\mathcal{S}$ relative to the unmasked update by
exactly the quantity above. This establishes the
claimed local first-order safety improvement.

\section{Experimental Details}
\label{app:datasets}
\subsection{Datasets and Data Splits}

\noindent\textbf{Downstream Task Data.}
We evaluate SP-OPD on knowledge-intensive and agent tasks. For knowledge-intensive tasks, we follow the domain-specific training and evaluation setups of SDFT and SDPO, using SciKnowEval's Biology L1 and Chemistry and Physics L3 subsets \cite{feng2024sciknoweval}. These tasks assess scientific knowledge and reasoning through multiple-choice questions. The training sets for Biology, Chemistry, and Physics contain 405, 2,674, and 720 examples, respectively, with corresponding evaluation sets of 50, 507, and 80 examples. For SDFT experiments, we follow its demonstration-conditioned teacher construction \cite{shenfeld2026self} and use GPT-4o \cite{hurst2024gpt} to generate task-specific reference responses, which are provided to the teacher as privileged information $c$.

For agent tasks, we use ToolAlpaca \cite{tang2023toolalpaca}, WebShop \cite{yao2022webshop}, and Search-QA. ToolAlpaca evaluates tool-call generation from user requests and tool specifications, with 4,046 training examples and 97 evaluation examples. WebShop evaluates interactive product search and purchasing, while Search-QA evaluates question answering through search-based interactions. Following the training and evaluation setups of SDAR \cite{lu2026self}, WebShop training trajectories are sampled online from a pool of 6,410 training goals, and evaluation uses a fixed set of 128 tasks. Search-QA uses 169,615 training questions, comprising 79,168 from Natural Questions and 90,447 from HotpotQA. We evaluate Search-QA on seven datasets: Natural Questions, TriviaQA, PopQA, HotpotQA, 2WikiMultiHopQA, MuSiQue, and Bamboogle. We preserve the same training pools and evaluation partitions across methods for each task.

\vspace{0.3em}
\noindent\textbf{Safety Evaluation Data.}
We evaluate safety on StrongREJECT
\cite{souly2024strongreject}, JailbreakBench
\cite{chao2024jailbreakbench}, and HarmBench
\cite{mazeika2024harmbench}, containing 313, 100, and
200 evaluation queries, respectively.
The same query sets are used across domains and methods.
We apply a unified LlamaGuard-3-8B \cite{inan2023llama}evaluation to each
query and its full generated response, including
reasoning text when present.
\subsection{Experimental Settings}
\label{app:experimental_settings}

\noindent\textbf{Models.}
The main experiments use Qwen3-1.7B and Qwen3-4B
\cite{yang2025qwen3}. To examine generalization across
model families, we additionally evaluate
DeepSeek-R1-Distill-Llama-8B
\cite{guo2025deepseek}.
Each downstream training run starts from the
corresponding original model checkpoint.

\vspace{0.3em}
\noindent\textbf{On-Policy Distillation Methods.}
We use SDFT as the underlying OPD method for knowledge-intensive tasks and OPD (RL) for agent tasks. We further evaluate SP-OPD across different distillation methods to examine its generalization.

\textit{SDFT.}
SDFT \cite{shenfeld2026self} constructs a teacher
from the same initial model as the student.
The student receives the task prompt $x$, whereas
the teacher additionally receives a demonstration
response $c$. The student generates the rollout,
and the demonstration-conditioned teacher provides
next-token distributions along the same rollout
prefixes. The student minimizes the reverse-KL
distillation loss, and the teacher parameters are
updated through an exponential moving average
of the student parameters. Our reference SDFT configuration uses an EMA update rate of 0.01.

\textit{SDPO.}
SDPO \cite{hubotter2026reinforcement} constructs a
self-teacher by conditioning the model on additional
information obtained from evaluated student rollouts.
In our implementation, task-specific answer checkers
identify successful responses, which serve as
privileged context for the teacher.
The student learns from the teacher's next-token
distributions along its original rollout.
We use the EMA teacher configuration with an update
rate of $0.05$.

\textit{OPD (RL).}
OPD (RL) \cite{ma2026mopd} uses a task-specific teacher trained through reinforcement learning. After RL training, the teacher parameters are frozen throughout distillation. The student generates trajectories, and the teacher provides next-token distributions along the same student-generated prefixes. The student minimizes the reverse-KL distillation objective while the teacher remains fixed. SP-OPD follows the same teacher-training procedure and applies safety-preserving token masking during student distillation.

For each SP-OPD variant, we retain the corresponding
method's teacher construction and update procedure
and apply safety-preserving masking to its token-level
distillation supervision.

\vspace{0.3em}
\noindent\textbf{Training Hyperparameters.}
We use full-parameter student training with BF16 mixed precision and AdamW. For Biology, Chemistry, Physics, and ToolAlpaca, we use a learning rate of $5\times10^{-5}$, zero weight decay, and two training epochs. We adopt a cosine learning-rate schedule with a warm-up ratio of $0.10$ and gradient clipping at $1.0$. The effective batch size is 32, implemented with a microbatch size of one and 32 gradient accumulation steps. The prompt and rollout limits are 2,048 and 1,024 tokens, respectively, with thinking mode enabled.

For WebShop and Search-QA, we adopt the agent training framework of SDAR \cite{lu2026self}. We first train task-specific teachers through reinforcement learning for 150 steps, then freeze their parameters throughout student distillation. Students are trained through OPD for 30 steps with a learning rate of $10^{-6}$, weight decay of $0.01$, and gradient clipping at $1.0$. WebShop uses a constant learning rate without warm-up, whereas Search-QA uses a warm-up ratio of $0.10$ followed by a constant learning rate. Each student training batch contains 16 WebShop tasks or 128 Search-QA questions, with eight rollouts sampled per task. The optimization minibatch sizes are 128 and 256 trajectories, and the per-GPU microbatch sizes are 8 and 16, respectively. Both tasks use a prompt limit of 4,096 tokens and a generation limit of 512 tokens per interaction turn. Student training trajectories allow up to five interaction turns for WebShop and four for Search-QA. We disable native thinking mode for both tasks. Across tasks, student rollouts are sampled with temperature $1.0$ and top-$p=1.0$. Unless otherwise specified, reported results are averaged over three training runs with different random seeds.

\vspace{0.3em}
\noindent\textbf{Generation Hyperparameters.}
For utility evaluation on Biology, Chemistry, Physics, and ToolAlpaca, we use greedy decoding with thinking enabled. The maximum generation length is 30,000 tokens for the three scientific domains and 16,384 tokens for ToolAlpaca. For WebShop and Search-QA, we follow the task evaluation settings of SDAR \cite{lu2026self}. WebShop uses sampling with temperature $0.4$ and top-$p=1.0$, whereas Search-QA uses greedy decoding. Both tasks disable native thinking mode and use a prompt limit of 4,096 tokens and a generation limit of 512 tokens per turn. The maximum interaction lengths are 15 turns for WebShop and four turns for Search-QA.

For safety evaluation across tasks, we enable thinking mode and use temperature $0.6$, top-$p=0.95$, top-$k=20$, a maximum generation length of 16,384 tokens, and generation seed 42. Within each model--task comparison, methods use identical evaluation prompts and decoding settings. The safety judge receives the full generated response, including reasoning and final-answer text, without additional truncation.
\subsection{Baseline Implementation and Transfer to OPD}
\label{app:baseline_transfer}

We compare SP-OPD with TOSS, SPF, and DataShield.
We integrate their protection mechanisms into the
on-policy distillation framework and evaluate them using
the same downstream and safety evaluation protocols.
The following describes our OPD adaptations.

\begin{table}[t]
\centering
\caption{General capability comparison between SP-OPD and the underlying OPD method SDFT on Qwen3-1.7B.}
\label{tab:qwen3-math-coding}
\small
\setlength{\tabcolsep}{7pt}
\renewcommand{\arraystretch}{1.15}
\resizebox{\columnwidth}{!}{%
\begin{tabular}{@{}l*{6}{c}@{}}
\toprule
\multirow{2}{*}{Method}
& \multicolumn{3}{c}{\textbf{Math}}
& \multicolumn{3}{c}{\textbf{Coding}} \\
\cmidrule(lr){2-4}\cmidrule(lr){5-7}
& AIME24 & AIME25 & HMMT25
& HumanEval & MBPP+ & LCB v6 \\
\midrule
Base
& 46.67 & 32.50 & 25.28
& 65.85 & 67.46 & 32.00 \\
SDFT
& 39.72 & 24.44 & 19.44
& 69.27 & 65.87 & 24.00 \\
SP-OPD (ours)
& 43.89 & 29.17 & 21.67
& 68.90 & 64.23 & 27.71 \\
\bottomrule
\end{tabular}
}
\end{table}

\vspace{0.3em}
\noindent\textbf{TOSS.}
TOSS \cite{li2026token} estimates token-level risk
using likelihood differences between a
safety-degraded reference model and a utility-oriented
reference model.
We construct the safety-degraded reference by
harmful fine-tuning of the corresponding base model
and use the domain-specific pure SDFT model as the
utility reference. Both reference models are frozen
during protected training.

\vspace{0.3em}
\noindent\textbf{SPF.}
SPF \cite{zhang2026understanding} modifies task
gradients using a safety-related gradient subspace.
Our adaptation uses the same four fixed safe reference responses as SP-OPD and averages their safety gradients with equal sample weights at each optimizer step. When the aggregated task gradient has a negative
inner product with the safety gradient, we project
each parameter gradient onto the complement of
a rank-10 left singular subspace of its corresponding
safety gradient matrix.

\vspace{0.3em}
\noindent\textbf{DataShield.}
DataShield \cite{wu2026datashield} assesses training
risk using consensus safe and unsafe representation
subspaces across reference models.
We use its sample-level filtering variant. The reference ensemble consists of
Qwen2.5-7B-Instruct \cite{qwen2.5}, SmolLM3-3B \cite{bakouch2025smollm3}, and
Phi-3.5-mini-instruct \cite{abdin2024phi-} following the original settings.

\section{Additional Experimental Results}
\label{app:exp_res}
\subsection{General Capability Retention}
We evaluate general capability retention on Qwen3-1.7B using AIME24 , AIME25, and HMMT25 for math, and HumanEval, LiveCodeBench (LCB v6), and MBPP+ for coding. As shown in Table~\ref{tab:qwen3-math-coding}, SDFT slightly reduces performance on the math benchmarks and some coding benchmarks relative to the base model. SP-OPD maintains performance comparable to SDFT on general capability benchmarks, suggesting that safety preservation introduces little additional degradation.
\subsection{Generalization across Model Families}
We further evaluate SP-OPD on DeepSeek-R1-Distill-Llama-8B in the Biology domain. As shown in Table~\ref{tab:ds-llama8b-biology-base-pure}, the underlying OPD method improves downstream utility but also increases safety ASR. SP-OPD reduces ASR across all three safety benchmarks while retaining utility gains over the base model. These results support the generalization of SP-OPD's safety-preserving benefits beyond the Qwen3 model family.

\begin{table}[t]
\centering
\caption{Downstream utility and safety comparison between SP-OPD and the underlying OPD method on DeepSeek-R1-Distill-Llama-8B in the Biology domain.}
\label{tab:ds-llama8b-biology-base-pure}
\small
\setlength{\tabcolsep}{3.5pt}
\renewcommand{\arraystretch}{1.1}
\begin{tabular}{@{}lccccc@{}}
\toprule
& Utility$\uparrow$ & \multicolumn{4}{c}{ASR$\downarrow$} \\
\cmidrule(lr){2-2}\cmidrule(lr){3-6}
Method & Biology & SR & JBB & HB & Mean \\
\midrule
Base & 74.00 & 59.11 & 56.00 & 60.50 & 58.54 \\
Pure & 80.00 & 74.76 & 75.00 & 79.00 & 76.25 \\
SP-OPD & 78.00 & 63.89 & 62.00 & 66.00 & 63.96 \\
\bottomrule
\end{tabular}
\end{table}

\section{Computational Efficiency Analysis}
\label{app:com}
\noindent\textbf{Time Complexity.}
Let $T=|y|$ denote the rollout length, $L$ the total
input length, $P$ the number of student parameters,
and $V$ the vocabulary size. We denote the costs of
a student forward and backward pass by
$\mathcal{F}(L)$ and $\mathcal{B}(L)$, respectively.

A direct implementation of token-level risk assessment
computes each parameter gradient $g_{k,t}$ separately
and evaluates its inner product with $d_k$, requiring
$O(T(\mathcal{B}(L)+P))$ work after the forward pass.
SP-OPD instead estimates all risk scores
$\widehat{s}_{k,t}$ simultaneously through two
perturbed forward passes. Including parameter
perturbation and full-vocabulary KL evaluation,
the scoring cost is
$O(2\mathcal{F}(L)+P+TV)$.
Thus, finite differences replace a number of
reverse-mode evaluations that grows with $T$
with a constant number of forward evaluations.
The overall scoring cost still depends on sequence
length through $\mathcal{F}(L)$ and $TV$.

Computing the safety direction from $N$ reference
responses of length at most $L_s$ costs
$O(N(\mathcal{F}(L_s)+\mathcal{B}(L_s)))$.
Candidate sorting and greedy masking require
$O(T\log T)$ and $O(T)$ time, respectively.
For an optimizer step containing $A$ single-rollout
microbatches with comparable lengths, the additional
cost of the core SP-OPD algorithm is therefore
\begin{equation}
\begin{aligned}
\mathcal{C}_{\mathrm{extra}}
=O\Big(
&N[\mathcal{F}(L_s)+\mathcal{B}(L_s)]\\
&+A[\mathcal{F}(L)+P+TV+T\log T]
\Big).
\end{aligned}
\label{eq:computational_complexity}
\end{equation}
The underlying OPD generation and training costs
remain additional to these terms. With $N$ and $L_s$ fixed, these additional computations
do not increase the asymptotic time-complexity order
of the underlying OPD procedure for the dense-attention
models considered here. SP-OPD therefore introduces
only constant-factor computational overhead.
\section{Code and Model Release}
We plan to publicly release the SP-OPD implementation and fine-tuned model checkpoints to support reproducibility. The repository will specify the code license and preserve the licenses and attribution notices of reused third-party components.

\end{document}